\documentclass{article} %
\usepackage[T1]{fontenc}
\usepackage{iclr2027_conference,times}

\usepackage{amsmath,amsfonts,bm}

\def\eqref#1{equation~\ref{#1}}

\def\1{\bm{1}}

\DeclareMathAlphabet{\mathsfit}{\encodingdefault}{\sfdefault}{m}{sl}
\SetMathAlphabet{\mathsfit}{bold}{\encodingdefault}{\sfdefault}{bx}{n}

\renewcommand{\eqref}[1]{(\ref{#1})}

\usepackage{amssymb}                 %
\usepackage{graphicx}                %
\usepackage{subcaption}              %
\usepackage{booktabs}                %
\usepackage{multirow}                %
\usepackage{makecell}                %
\usepackage{siunitx}                 %
\usepackage{xcolor}                  %
\usepackage{algorithm}               %
\usepackage{algpseudocode}           %
\usepackage{xspace}                  %
\usepackage{url}
\usepackage{hyperref}                %
\hypersetup{colorlinks=true, citecolor=blue!60!black, linkcolor=red!60!black, urlcolor=magenta!70!black}

\makeatletter
\let\en@ORIGtable\table
\renewcommand{\table}{\@ifnextchar[{\en@tableopt}{\en@ORIGtable[htbp]}}
\def\en@tableopt[#1]{\en@ORIGtable[htbp]}
\let\en@ORIGfigure\figure
\renewcommand{\figure}{\@ifnextchar[{\en@figureopt}{\en@ORIGfigure[htbp]}}
\def\en@figureopt[#1]{\en@ORIGfigure[htbp]}
\makeatother

\graphicspath{{figures/}}            %

\newcommand{\method}{GrowBrep\xspace}
\newcommand{\brep}{B-Rep\xspace}

\ifdefined\XeTeXversion
  \newcommand{\tabbest}[1]{\mbox{$\boldsymbol{#1}$}}
\else
  \newcommand{\tabbest}[1]{\textbf{#1}}
\fi

\definecolor{deltagreen}{HTML}{1B7F3B}
\newcommand{\tabdelta}[1]{\textsuperscript{\textcolor{deltagreen}{#1}}}
\newcommand{\tabdeltapad}{\phantom{\tabdelta{+0.00}}}
\definecolor{deltared}{HTML}{B3261E}
\newcommand{\tabdeltaneg}[1]{\textsuperscript{\textcolor{deltared}{#1}}}

\title{\method: Growing Closed \brep{} Shells One Face at a Time under Grammar Constraints}

\newif\ifarxiv
\arxivtrue

\ifarxiv
\author{Zidian Qiu$^{1}$\thanks{Work done during an internship at Meshy LLC.}\hspace{0.45em}\enspace
Rendong Liang$^{2}$\enspace Jiale Xu$^{2}$\enspace Shurui Liu$^{1}$\enspace
Ancong Wu$^{1}$\thanks{Corresponding author: \texttt{wuanc@mail.sysu.edu.cn}.}\hspace{0.45em}\enspace Yuanming Hu$^{2}$ \\
\normalfont $^{1}$Sun Yat-sen University \qquad $^{2}$Meshy LLC, Sunnyvale, California}
\iclrfinalcopy
\else
\author{Anonymous Authors \\
Anonymous Institution \\
\texttt{anonymous@example.com}}
\fi

\begin{document}

\maketitle
\ifarxiv\lhead{Preprint.}\fi

\begin{abstract}
Boundary representation (B-Rep) is the native format of computer-aided design (CAD),
and generating it means producing continuous geometry and discrete topology at the same
time, with topology as a hard constraint. A \brep is usable downstream only if it
closes into a solid, yet existing generators do not enforce closure while generating
and can only check it after decoding.
We present \method, an autoregressive \brep generator that makes closure a property of
its sequence grammar. \method serializes a solid as a shell that grows one face at a
time along a frontier of open edges. Each edge is introduced exactly once and closed
exactly once by a second half-edge, and the sequence cannot end while any edge remains
open, so every sequence the model is allowed to finish describes a combinatorially
closed, consistently
oriented shell. The grammar does not constrain geometry, which the model still has
to learn. Geometry is tokenized by per-primitive autoencoders with a finite
scalar quantization bottleneck. A decoder-only transformer generates the sequence,
conditioned on a complexity token and optionally on an input point cloud, and illegal
tokens are masked out at every decoding step. On ABC-1M, 81.7\% of \method's generation
attempts yield valid watertight solids, versus 49.0\% for the strongest baseline, under
the same strict validity check on every attempt of every method without rejection
sampling. On the distribution-level metrics (COV, MMD, and JSD) it is comparable to the
strongest baselines. Conditioned on point clouds, it produces a valid solid for 80.0\%
of the inputs, compared with 51.6\% for the closest prior method on its own published
test set, at $65\times$ lower cost per cloud. Drawing five independent samples per
cloud and keeping the first valid solid raises validity to 95.8\%.

\end{abstract}

\section{Introduction}
\label{sec:intro}

Mechanical CAD is authored and exchanged in boundary representation (B-Rep). Surfaces
and curves are given in analytic parametric form, and faces are trimmed by loops and
joined along shared edges into a shell. Unlike a mesh, which approximates a surface
with planar facets, a \brep records the exact surfaces and their trimming boundaries.
Downstream operations such as machining-feature recognition, simulation meshing, and
assembly mating refer to these faces and edges directly, and a designer can edit the part
face by face \citep{complexgen2022, solidgen2023}. Converting a \brep to a mesh, a voxel
grid, or a signed distance field discards both: the type and parameters of each
surface, and the loops that trim each face. Errors in the two are not symmetric: a
slightly worse surface fit gives a slightly worse part, whereas a single topological
error can prevent the part from being built. A shell is closed and consistently oriented only if every edge is
visited by exactly two half-edges (oriented uses of the edge by a loop) of opposite
orientation. If a single edge is visited only once, the shell is open and the CAD kernel
cannot form a solid from it, however well the surfaces are fitted.

Existing methods take one of two routes. Diffusion-based methods generate the geometry
of faces, edges, and vertices at once and obtain the relations between primitives
either by geometric matching afterwards or from a separate topology model
\citep{brepgen2024, dtgbrepgen2025}. Autoregressive methods generate quantized
primitives one after another and represent the connections between them with pointers
or indices \citep{autobrep2025, breparg2026}. On either route, topology is an output
the model must predict, and closure can be judged only after all primitives have been
decoded and assembled. A few wrong connections then invalidate the solid.

Our key idea, sketched in Figure~\ref{fig:grow}, is to make the sequence describe
how a shell is built. The model starts from a seed face and grows the shell face by face
along a frontier, the set of currently open edges. The frontier is the topological
state, so closure and orientation consistency become tests of token legality applied
during sampling. The guarantee is combinatorial: the decoded boundary curves of a face
can still be wound inconsistently or cross one another on its surface, and such geometric
errors cause most of the remaining failures (Section~\ref{sec:decoding},
Appendix~\ref{sec:limitations}).

Our contributions are as follows.
\begin{itemize}
  \item We propose a growth sequence for \brep solids whose unit is the face.
    Generation starts from a seed face and expands along the frontier of open edges,
    recording the shell as a sequence of new and reused edges.
  \item Using the frontier state carried by the sequence, we enforce closure at
    decoding time: an edge that has already been closed cannot be used again, a
    non-existent edge cannot be referenced, and generation cannot end while the
    frontier is non-empty. Because the decoder chooses only among legal tokens,
    combinatorial closure of the shell becomes a property of the sequence itself.
  \item We evaluate unconditional and point-cloud-conditioned generation under the
    same protocol and show that \method raises validity: 81.7\% of
    unconditional attempts and 80.0\% of single point-cloud-conditioned samples yield
    valid solids, with geometric fidelity comparable to the strongest baselines.
  \item We exploit the low cost of a single point-cloud-conditioned sample. Taking up
    to five independent samples per cloud and keeping the first that passes the
    validity check raises validity from 80.0\% to 95.8\%. Even with all five samples counted, the total cost stays about $13\times$
    below that of DualBrep \citep{dualbrep2026}.
\end{itemize}

\section{Related Work}
\label{sec:related}

\paragraph{CAD construction sequences.}
Sketch-and-extrude and other program-synthesis approaches write CAD as executable
commands or constraint programs and let a kernel build the solid
\citep{deepcad2021, skexgen2022, vitruvion2022, text2cad2024, cadrecode2025}. Because
the kernel builds the solid, a program that executes usually yields a valid solid, but
the operator set and the available construction histories limit what these methods can
express. Sketch-and-extrude with line, arc, and circle profiles, the operator set of most
learned program generators \citep{deepcad2021, skexgen2022, text2cad2024, cadrecode2025},
produces only planar and cylindrical faces, whereas $46.3\%$ of the solids in our ABC-1M
test reference contain another surface type and $20.9\%$ contain a free-form surface
(Appendix~\ref{sec:app_coverage}). \method generates the \brep directly.

\paragraph{Diffusion-based \brep generation.}
Diffusion-based methods generate the geometry of all faces and edges at once and obtain
their connections separately, either from geometric proximity after decoding or from a
dedicated topology model
\citep{brepgen2024, brepdiff2025, hola2025, ftc2026, dualbrep2026, dtgbrepgen2025,
hifibrep2026, hidigen2026, tgdiff2026}. Some of them predict or constrain the topology
before the geometry, but in all of them validity is checked only after the geometry has
been generated and assembled.

\paragraph{Autoregressive \brep generation.}
Closest to our work are methods that quantize a \brep into tokens and predict them
one by one. SolidGen \citep{solidgen2023} synthesizes a solid in the hierarchical
order of vertices, edges, and faces with three separate models and, following PolyGen
\citep{polygen2020}, masks invalid logits at sampling time, including the local
constraint that an edge is referenced by at most two faces. Stitch-A-Shape
\citep{stitchashape2025} follows the same bottom-up order but samples only the vertices
autoregressively, predicting edges, loops, and surfaces with feed-forward networks.
AutoBrep
\citep{autobrep2025} orders faces by a breadth-first traversal of face adjacency and
represents connections with pointers into a local window of already generated faces,
while BrepARG \citep{breparg2026} splits faces and edges into two sub-sequences, with
adjacency given by a pair of face indices per edge. BrepForge \citep{brepforge2026}
generates the wireframe autoregressively, each face as an ordered sequence of boundary
loops, and instantiates each surface from its boundary with a fitted geometric prior that
a network then refines. BrepGPT \citep{brepgpt2025} unifies
geometry and topology through a half-patch decomposition, and ParaCAD \citep{paracad2026}
generates parametric surfaces autoregressively from a point cloud and recovers edges and
vertices by intersecting the surfaces globally. The constraints these methods enforce
are local or syntactic. SolidGen's mask rules out a third use of an edge but not an
edge that is used only once, and a pointer or index layout keeps the sequence
self-consistent without guaranteeing that the shell closes. Our grammar instead makes
closure an invariant of the whole sequence: every edge is used exactly twice, with
opposite orientations, and the sequence cannot end before all edges are closed
(Section~\ref{sec:decoding}).

\section{Method}
\label{sec:method}

\begin{figure}[t]
  \centering
  \includegraphics[width=0.96\textwidth]{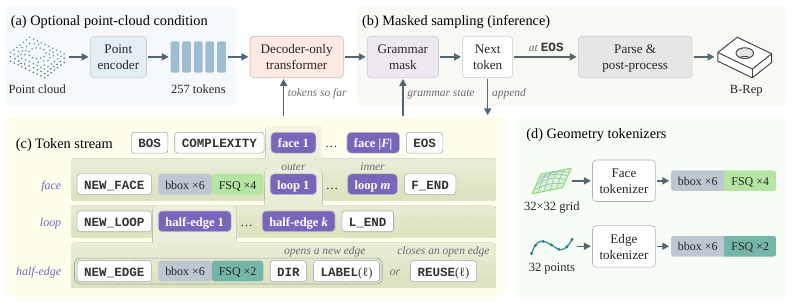}
  \caption{Overview of \method. A decoder-only transformer generates the token stream
  one token at a time. (a)~Optional point-cloud prefix tokens condition the generation.
  (b)~At inference, a grammar mask restricts the next token, and the completed
  sequence is parsed and post-processed into a \brep. (c)~The stream nests faces,
  loops, and half-edges. (d)~Per-primitive tokenizers encode each face and edge as
  bounding-box tokens and FSQ codes.}
  \label{fig:method}
\end{figure}

\subsection{B-Rep preliminaries}
\label{sec:setup}

A \brep solid consists of a combinatorial shell and the geometry attached to it. Let
$F$ denote its set of faces, $E$ its edges, and $V$ its vertices. Each face $f \in F$
carries an ordered list of loops; the first loop is the outer boundary and the
remaining loops are holes. Each loop is a cyclic sequence of half-edges, where a
half-edge is a pair $(e, o)$ of an edge $e \in E$ and an orientation
$o \in \{+1, -1\}$ recording whether the loop traverses $e$ along or against its
intrinsic direction. Geometrically, each face carries a $32 \times 32$ grid of points
sampled from its trimmed parametric surface, each edge $32$ points along its curve,
and each vertex a position; coordinates are normalized per solid into $[-1,1]^3$.

\subsection{Geometry representation}
\label{sec:tokenizer}

We adopt AutoBrep's per-primitive geometry tokenizer \citep{autobrep2025}
(Figure~\ref{fig:method}d): two small residual convolutional autoencoders \citep{dcae2025} with a finite scalar
quantization (FSQ) bottleneck \citep{fsq2024}, one for faces and one for edges. The face
codec maps the $32 \times 32 \times 3$ UV grid to a $16$-dimensional latent and
decodes it back to the same shape; the edge codec maps the $32 \times 3$ curve to an
$8$-dimensional latent. Quantization uses a $4$-dimensional lattice with
per-dimension levels $[8,5,5,5]$, so a face latent is split into $4$ tokens and an
edge latent into $2$. Each primitive also carries a bounding box given by two opposite
corners, whose six coordinates are quantized uniformly to $1{,}024$ levels over the
normalized range $[-1,1]$. In total, a face is encoded by $10$ geometry tokens and an
edge by $8$.

\begin{figure}[t]
  \centering
  \includegraphics[width=0.96\textwidth]{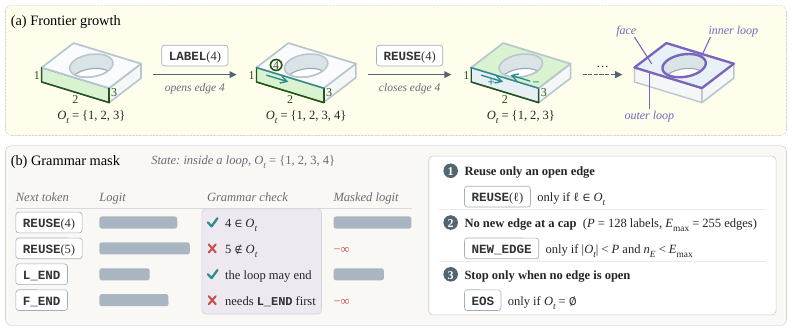}
  \caption{Frontier growth and the grammar mask. (a)~Opening an edge adds its label to
  the frontier $O_t$; a reuse from a neighboring face closes it with the opposite
  orientation. (b)~The mask admits \texttt{REUSE}$(\ell)$ only for $\ell \in O_t$,
  removes \texttt{NEW\_EDGE} at the caps, and admits \texttt{EOS} only when $O_t$ is
  empty.}
  \label{fig:grow}
\end{figure}

\subsection{Frontier-growth serialization}
\label{sec:grow}

\paragraph{Frontier.}
We serialize a solid by growing its shell one face at a time (Figure~\ref{fig:grow}a).
The traversal maintains
a frontier, the set of edges that have been introduced but used only once and still
need a second face. Generation starts from a seed face, whose entire boundary enters
the frontier. Every later face must attach to the frontier: its outer loop begins by
consuming an open edge, and each of its edges not yet seen is introduced and joins the
frontier. The traversal ends when the frontier is empty, at which point every edge has
been used exactly twice.

\paragraph{Token stream.}
The sequence is a list of faces (Figure~\ref{fig:method}c). Each face opens with a \texttt{NEW\_FACE} token,
followed by its geometry codes and then its loops, and closes with \texttt{F\_END}.
Each loop opens with \texttt{NEW\_LOOP} and closes with \texttt{L\_END}. The first
loop of a face is its outer loop and every later loop is a hole, so ``exactly one
outer loop per face'' holds by position and needs no extra constraint. Each loop
is a sequence of half-edges, and a half-edge takes one of two forms, opening a new
edge or closing one that is already open; the syntax of the stream is
\begin{align*}
\text{sequence} &::= \texttt{BOS}\ \texttt{COMPLEXITY}\ \text{face}^{+}\ \texttt{EOS} \\
\text{face} &::= \texttt{NEW\_FACE}\ b^{\mathrm{f}}_{1:6}\ q^{\mathrm{f}}_{1:4}\ \text{loop}^{+}\
   \texttt{F\_END} \\
\text{loop} &::= \texttt{NEW\_LOOP}\ \text{half-edge}^{+}\ \texttt{L\_END} \\
\text{half-edge} &::= \texttt{NEW\_EDGE}\ b^{\mathrm{e}}_{1:6}\ q^{\mathrm{e}}_{1:2}\ \texttt{DIR}\
   \texttt{LABEL}(\ell)\ \mid\ \texttt{REUSE}(\ell),
\end{align*}
where $b$ are the bounding-box tokens and $q$ the FSQ geometry codes of
Section~\ref{sec:tokenizer}, $\ell$ is a label, and \texttt{COMPLEXITY} is the
target-complexity token,
one of \texttt{EASY}, \texttt{MID}, \texttt{HARD}, or \texttt{UNCOND}. The sequence
contains no vertex tokens; vertices are recovered from curve endpoints at parse time
(Section~\ref{sec:assembly}).

The two half-edge forms are deliberately asymmetric. Opening an edge emits
\texttt{NEW\_EDGE}, its bounding-box and geometry tokens, a direction token, and a
label; closing an edge takes a single token. Sequence length scales with the number of
edges, which is half the number of half-edges. The intrinsic direction of an edge is
the direction in which its opening half-edge traverses it, so the opening half-edge
has $o = +1$ and the reusing half-edge $o = -1$; the direction token \texttt{DIR}
records whether the decoded curve runs along or against that direction. A label names
an edge while it stays open. Labels are drawn from a recycled pool of $P = 128$ labels: an
opened edge takes any label that is free at that moment, a choice left to the model
(training sequences use uniformly random free labels), and the label is returned when
the edge closes; \texttt{REUSE}$(\ell)$ closes the edge that currently carries label
$\ell$. Identifying an open edge with its label, the frontier after $t$ tokens is
\begin{equation}
O_t = \{\, \ell : \text{the last}\ \texttt{LABEL}(\ell)\ \text{is not followed by}\
  \texttt{REUSE}(\ell) \,\},
\label{eq:frontier}
\end{equation}
and $|O_t| \le P$ at all times. An edge is addressable as long as it is open,
regardless of how long ago it was opened.
We train a decoder-only transformer on these sequences with a next-token cross-entropy
loss that excludes the randomly assigned \texttt{LABEL} tokens.

\paragraph{Growth order.}
The grammar admits many growth orders, and an order whose peak frontier exceeds $P$
cannot be serialized, because each open edge occupies one label. We therefore grow
greedily to keep the frontier small: we seed from the face with the fewest edges and
always place the adjacent face that leaves the smallest frontier, with a breadth-first
fallback (Appendix~\ref{sec:app_impl}). A small frontier also keeps each label close
to its reuse.

\subsection{Grammar-constrained sampling}
\label{sec:decoding}

The syntax fixes what a sequence looks like; the grammar adds rules that tie the next
token to the current frontier. Let $\mathcal{A}_t$ denote the set of tokens the grammar
permits after the prefix $x_{1:t}$ (Figure~\ref{fig:grow}b).

\paragraph{Grammar rules.}
Beyond the syntax, the grammar has four rules. The outer loop of every face after the
seed must begin with a \texttt{REUSE}, which attaches the face to the frontier and keeps
the shell connected. The other three hold at the positions where the syntax admits the
token at all (a half-edge slot for \texttt{REUSE} and \texttt{NEW\_EDGE}, the face
boundary after \texttt{F\_END} for \texttt{EOS}), except the attach slot and full loops:
\begin{align}
\texttt{REUSE}(\ell) \in \mathcal{A}_t &\iff \ell \in O_t, \label{eq:reuse}\\
\texttt{NEW\_EDGE} \in \mathcal{A}_t &\iff n_E(t) < E_{\max} \ \wedge\ |O_t| < P, \label{eq:new}\\
\texttt{EOS} \in \mathcal{A}_t &\iff O_t = \emptyset, \label{eq:eos}
\end{align}
where $n_E(t)$ is the number of edges opened so far and $E_{\max} = 255$ is the largest
edge count for which every closed shell without inner loops fits within the parser's
primitive budget of $N = 512$; the second condition keeps a free label for the new
edge.
Rule~\eqref{eq:new} bounds the representation. Without it, a model that keeps opening
edges would generate until it exhausts the token budget, because \texttt{EOS} stays
illegal while any edge is open; once a cap is reached, \texttt{NEW\_EDGE} disappears,
the model can only reuse open edges, and $O_t$ drains until \texttt{EOS} becomes legal.
Skipping any removal that would empty the permitted set rules out deadlock.

\paragraph{Closed by construction.}
Combinatorially, a shell is closed and consistently oriented when every edge appears in
exactly two half-edges and the two carry opposite orientations. The first condition
rules out open edges and non-manifold edges; the second means that the two faces
meeting at an edge traverse it in opposite directions, so their orientations agree.
Both are necessary for a generated \brep to become a solid, and the rules above enforce
both.

\noindent\textbf{Closure guarantee.} Every token sequence that ends with \texttt{EOS}
and satisfies $x_{t+1} \in \mathcal{A}_t$ at every step describes a connected shell in
which every edge appears in exactly two half-edges, with opposite orientations.

Indeed, \texttt{NEW\_EDGE} gives an edge its first use and puts its
label in $O_t$. By~\eqref{eq:reuse} a second use must name a label in $O_t$, and the
reuse removes it, so no sequence can express a third use. A reuse is the reversed twin
of the opening half-edge, so the two uses have opposite orientations.
By~\eqref{eq:eos} the sequence cannot end while an edge has a single use, and the
attach rule makes every face share an edge with an earlier one.

The guarantee holds regardless of what the model has learned, but it is
combinatorial. It does not constrain vertices, so the faces around a vertex need not
form a single fan, and it does not prevent a loop from intersecting itself
geometrically; whether the kernel accepts the result as a watertight solid depends on
how accurately the surfaces and curves are fitted and on the post-processing
(Section~\ref{sec:assembly}).

\paragraph{Masked sampling.}
This guarantee is a statement about sequences, and the training
sequences satisfy it by construction; masking makes it hold for every sample as well.
At each step we sample from the model distribution restricted to $\mathcal{A}_t$
(Figure~\ref{fig:method}b),
\begin{equation}
\tilde p_\theta(x_{t+1} \mid x_{1:t}) =
\frac{p_\theta(x_{t+1} \mid x_{1:t})\,\mathbf{1}[x_{t+1} \in \mathcal{A}_t]}
     {\sum_{x \in \mathcal{A}_t} p_\theta(x \mid x_{1:t})},
\label{eq:masked}
\end{equation}
so every sampled token lies in $\mathcal{A}_t$; we set the logits outside
$\mathcal{A}_t$ to $-\infty$ before temperature and nucleus sampling. An incremental
state machine produces
$\mathcal{A}_t$; it tracks $O_t$, the number of half-edges in the current loop and of
loops in the current face, and the number of edges opened so far, and it updates in
constant time per token. If $\mathcal{A}_t$ is ever empty we raise an error rather
than lift the mask, since silently lifting it would void the guarantee
unnoticed.

\subsection{Parsing and post-processing}
\label{sec:assembly}

Parsing a completed sequence yields exact per-type primitive counts, the full half-edge
topology, and the quantized codes; one batched pass of the codec decoder produces the
face grids and edge curves. Prior methods merge edge endpoints into vertices by
geometric proximity \citep{brepgen2024, breparg2026, hola2025} or derive them from
curve intersections \citep{dualbrep2026}, and a single wrong split leaves a loop open
while a wrong merge changes the topology. We instead recover vertices without distance
thresholds, by a union-find over the $2|E|$ curve endpoints driven by the decoded
loops. Write $h^{\mathrm{in}}$ and $h^{\mathrm{out}}$ for the entry and exit endpoints
of half-edge $h$, that is, the start and end of its edge in its intrinsic direction,
swapped when $o = -1$. For every loop $(h_1, \dots, h_k)$ we identify
\begin{equation}
h_i^{\mathrm{out}} \sim h_{i+1}^{\mathrm{in}}, \qquad i = 1, \dots, k, \qquad
h_{k+1} := h_1;
\label{eq:junction}
\end{equation}
the equivalence classes of the endpoints under $\sim$ are the vertices $V$, positioned
at the decoded curve endpoints, so their number and membership are fixed by the
topology. The \texttt{DIR} tokens
tell the parser which physical endpoint of each edge meets which vertex, and hence
which curves to flip.

Post-processing turns the decoded grids and polylines into a parametric solid: it fits
each face to the lowest-residual plane, cylinder, sphere, cone, or torus, falling back
to a B-spline, fits each edge to a line, circular arc, ellipse, or cubic curve,
partitions the half-edge topology into kernel-level wires, and sews the faces. Because
no single tolerance suits all shapes, the export retries in a fixed order, the
validity ladder: analytic primitives, then surface reconciliation, then a B-spline
refit, returning the first result that passes the strict validity check, else a final
boundary snap (Appendix~\ref{sec:app_impl}). Tolerances scale with the extent of the
decoded shape.

\section{Experiments}
\label{sec:experiments}

We evaluate \method on unconditional and point-cloud-conditioned generation with a
GPT-style decoder-only transformer \citep{gpt32020} of $406$\,M parameters ($453$\,M
with the codec decoder; Appendix~\ref{sec:app_impl}). Unless stated otherwise, all numbers use one untuned sampling
configuration ($T = 1.0$, top-$p$ $= 0.9$, no classifier-free guidance).

\begin{table}[t]
\centering
\caption{Unconditional \brep{} generation; distribution metrics use the ABC-1M test set as reference.}
\label{tab:main_uncond_10k}
\footnotesize
\setlength{\tabcolsep}{2.5pt}
\newsavebox{\uncondtab}
\sbox{\uncondtab}{%
\begin{tabular}{lrrrrrrrr}
\toprule
Method & \#params & \multicolumn{2}{c}{ms/face$\downarrow$} & Build\%$\uparrow$ & Valid\%$\uparrow$ & COV\%$\uparrow$ & MMD$\downarrow$ & JSD$\downarrow$ \\
\cmidrule(lr){3-4}
 & (M) & sampling & post-proc. &  &  &  & ($\times 10^{2}$) & ($\times 10^{2}$) \\
\midrule
BrepGen \citep{brepgen2024} & 292 & 681.2 & \tabbest{53} & 34.57 & 32.49 & 65.56 & \tabbest{1.438} & 1.820 \\
DTGBrepGen \citep{dtgbrepgen2025} & \tabbest{178} & \tabbest{64.9} & 417 & 37.60 & 30.02 & 56.06 & 1.629 & 1.525 \\
BrepDiff$^{\dagger}$ \citep{brepdiff2025} & 260 & 141.1 & 1711 & 44.06 & 31.55 & 63.89 & 1.522 & 1.481 \\
AutoBrep$^{\dagger}$ \citep{autobrep2025} & 1034 & 175.2 & 93 & 74.37 & 48.98 & \tabbest{69.77} & 1.473 & 1.546 \\
\midrule
\textbf{\method} & 453 & 78.2 & 329 & \tabbest{97.25} & \tabbest{81.65} & 69.60 & 1.447 & \tabbest{1.392} \\
\bottomrule
\end{tabular}}
\ifdim\wd\uncondtab>\linewidth
  \resizebox{\linewidth}{!}{\usebox{\uncondtab}}\sbox{\uncondtab}{\hbox to\linewidth{}}%
\else
  \usebox{\uncondtab}%
\fi
\par\vspace{2pt}\raggedright\noindent\hspace*{\dimexpr(\linewidth-\wd\uncondtab)/2\relax}%
\scriptsize
$^{\dagger}$~We use the authors' released weights.
\end{table}

\subsection{Setup}
\label{sec:protocol}

\paragraph{Dataset and baselines.}
We use the ABC-1M data split \citep{abc2019, autobrep2025} (Appendix~\ref{sec:app_data})
and evaluate all methods on its test set. We train BrepGen \citep{brepgen2024} and DTGBrepGen
\citep{dtgbrepgen2025} on the same split ourselves; for BrepDiff \citep{brepdiff2025} and
AutoBrep we use the released weights. Appendix~\ref{sec:app_more_baselines} adds BrepARG
\citep{breparg2026} and HiFi-BRep \citep{hifibrep2026}, both with their released weights
and fine-tuned on our data, and BrepGPT \citep{brepgpt2025} trained on our data because
no weights are released.

\paragraph{Unconditional generation.}
Each method generates about $10{,}000$ shapes. We report two rates over generation
attempts: \textbf{Build\%}, the fraction of attempts that write a STEP file, and
\textbf{Valid\%}, the fraction that also pass the watertight-solid check of the Open
CASCADE Technology (OCCT) kernel \citep{occt2026} (Appendix~\ref{sec:app_metrics}). The gap
between them separates failures to parse from failures to close. For distribution-level quality we report
Coverage (COV), Minimum Matching Distance (MMD), and Jensen--Shannon Divergence (JSD)
with the standard implementation \citep{brepgen2024}. Uniqueness (Uniq\%) is the
fraction of valid solids that do not duplicate another generated solid
(Table~\ref{tab:ablation_sampling_uncond}). Each evaluation uses $1{,}000$ reference
shapes from the test set and $3{,}000$ generated shapes; we report the mean of $10$
evaluations.

\paragraph{Point-cloud-conditioned generation.}
The input cloud consists of $4{,}096$ points sampled uniformly by area from the surface
of the ground-truth solid. A frozen Michelangelo encoder \citep{michelangelo2023}
maps the cloud to $257$ prefix tokens (Figure~\ref{fig:method}a).
\textbf{Valid\%} is defined as above. Fidelity is measured by \textbf{CD}, the
bidirectional Chamfer distance between points sampled on the generated and the
ground-truth surfaces, and by \textbf{F-score}, the bidirectional F1 score averaged over
five absolute distance thresholds.

\subsection{Unconditional generation}
\label{sec:exp_uncond}

Table~\ref{tab:main_uncond_10k} shows that \method turns $81.65\%$ of its
generation attempts into valid watertight solids, versus $48.98\%$ for the strongest
baseline, and writes a STEP file for $97.25\%$ of attempts versus $74.37\%$. On the
three distribution metrics it is comparable to the strongest baselines, with the best
JSD and the second-best MMD and coverage. \method reaches these numbers with
$2.3\times$ fewer parameters than AutoBrep and $2.2\times$ faster sampling per face.
End to end it is slower, $407$ versus
$268$\,ms per face, because four-fifths of our per-face cost is the post-processing
ladder, which spends CPU time to recover solids.

\begin{figure}[t]
  \centering
  \includegraphics[width=0.76\textwidth]{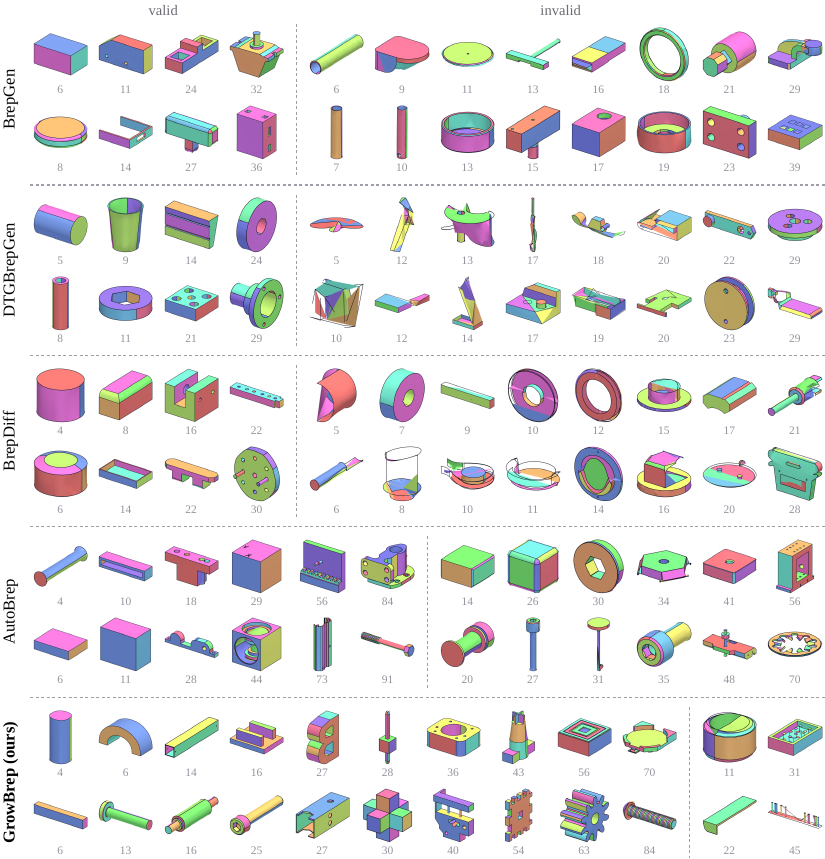}
  \caption{Unconditional samples, $24$ per method in two rows: valid solids left of the
  dashed line and built-but-invalid samples (a STEP file is written but the validity
  check fails) right of it, split according to each method's validity rate in
  Table~\ref{tab:main_uncond_10k}. Each side is sorted by ascending face count (shown
  below each sample).}
  \label{fig:uncond_gallery_random}
\end{figure}

Figure~\ref{fig:uncond_gallery_random} shows valid and built-but-invalid samples of
each method, sorted by face count. Across all samples, no valid solid of the three
diffusion baselines has more than $50$ faces, although BrepGen and DTGBrepGen were
trained on our training set, which contains parts of up to $100$ faces; AutoBrep and
\method both produce valid parts with more than $80$ faces. The valid \method samples
include analytic and free-form surfaces, holes, inner loops, and tangent faces.

\subsection{Point-cloud-conditioned generation}
\label{sec:exp_cond}

\begin{table}[t]
\centering
\caption{Point-cloud-conditioned \brep{} generation ($1{,}000$ test clouds; CD and F-score
are computed on the $501$ clouds for which both DualBrep and \method produce geometry).}
\label{tab:cond_pc}
\small
\setlength{\tabcolsep}{6pt}
\begin{tabular}{lrrrrr}
\toprule
 & & \multicolumn{2}{c}{s/cloud$\downarrow$} & \multicolumn{2}{c}{Fidelity} \\
\cmidrule(lr){3-4} \cmidrule(lr){5-6}
Method & Valid\%$\uparrow$ & sampling & post-proc. & CD$\downarrow$ & F-score$\uparrow$ \\
\midrule
DualBrep \citep{dualbrep2026} & 51.6          & 41.5 & 794.4 & 0.0365          & 0.423 \\
CAD-Recode$^{\ddagger}$ \citep{cadrecode2025} & 85.6 & 0.51 & 0.60 & 0.0467 & 0.400 \\
cadrille$^{\ddagger}$ \citep{cadrille2026} & \tabbest{99.9} & \tabbest{0.30} & \tabbest{0.57} & 0.0402 & 0.418 \\
\midrule
\textbf{\method (ours)}, $K = 1$   & 80.0          & 2.2 & 10.6 & 0.0342          & 0.439 \\
\textbf{\method (ours)}, $K = 5$   & 95.8 & 11.1 &  53.0 & \tabbest{0.0335} & \tabbest{0.443} \\
\bottomrule
\end{tabular}
\par\vspace{2pt}\scriptsize
$^{\ddagger}$~Language models fine-tuned on synthetic CadQuery programs; released weights,
greedy decoding, one program per cloud, and a program that fails to execute counts as
invalid. cadrille produces geometry on all $501$ clouds and CAD-Recode on $473$ of them;
CAD-Recode's CD and F-score are over those $473$ (DualBrep $0.0362$ and $0.423$, \method
$K = 1$ $0.0341$ and $0.440$ on the same set). Both are timed on an RTX 4090.
\end{table}

\begin{figure}[t]
  \centering
  \includegraphics[width=\textwidth]{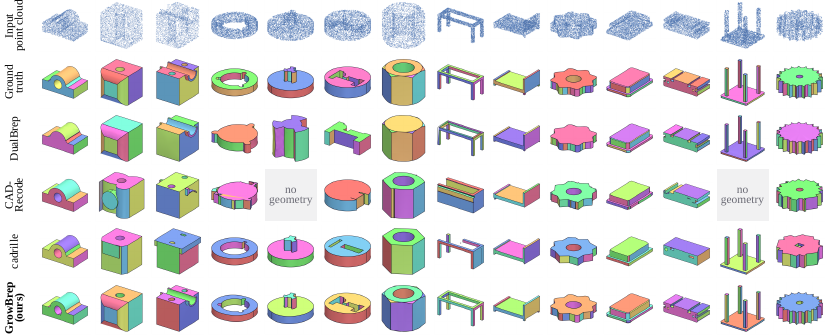}
  \caption{Point-cloud-conditioned generation. From top to bottom: input point cloud,
  ground truth, DualBrep, CAD-Recode, cadrille, and \method; columns are sorted by
  ascending ground-truth face count. A cell marked \emph{no geometry} means that
  CAD-Recode's program failed to execute.}
  \label{fig:cond_pc_gallery}
\end{figure}

Conditioned on point clouds, \method generates a valid solid for $80.0\%$ of the
$1{,}000$ input clouds (Table~\ref{tab:cond_pc}), versus $51.6\%$ for DualBrep,
measured under the OCCT version it specifies on clouds from its published test list
(Appendix~\ref{sec:app_protocol}). On the
clouds for which both methods produce geometry, \method's Chamfer distance is lower by
$0.0023$ on average, so the higher validity does not come at the expense of fidelity.
Table~\ref{tab:cond_pc} also includes CAD-Recode \citep{cadrecode2025} and cadrille
\citep{cadrille2026}, language models fine-tuned to write CadQuery programs. They produce a
valid solid for $85.6\%$ and $99.9\%$ of the clouds, because the kernel builds the solid
from an executed program, but on the clouds where both they and \method produce geometry
their Chamfer distance is higher than ours by $0.0126$ and $0.0060$, and every face they
produce is planar or cylindrical (Appendix~\ref{sec:app_coverage}).
Figure~\ref{fig:cond_pc_gallery} shows generations next to the ground truth, DualBrep,
CAD-Recode, and cadrille, with columns ordered by ground-truth complexity; on these shapes
our
reconstructions are more faithful than DualBrep's, and the gap is widest on complex
shapes.

\begin{table}[t]
\centering
\begin{minipage}[t]{0.51\textwidth}
  \vspace{0pt}
  \centering
  \caption{Best-of-$K$ for \method, point-cloud-conditioned.}
  \label{tab:bestofk}
  \small
  \renewcommand{\arraystretch}{1.12}
  \renewcommand{\tabbest}[1]{\textbf{#1}}
  \setlength{\tabcolsep}{4pt}
  \begin{tabular}{lrrrr}
\toprule
$K$ & Build\%$\uparrow$ & Valid\%$\uparrow$ & CD$\downarrow$ & F-score$\uparrow$ \\
\midrule
\multicolumn{5}{l}{\emph{Test set} ($1{,}000$ clouds)} \\
1 & 96.80 & 80.00 & 0.03589 & 0.4330 \\
2 & 98.20 & 88.80 & 0.03558 & 0.4352 \\
3 & 99.00 & 93.00 & 0.03529 & 0.4371 \\
4 & \tabbest{99.10} & 94.90 & 0.03492 & 0.4380 \\
5 & \tabbest{99.10} & \tabbest{95.80} & \tabbest{0.03490} & \tabbest{0.4382} \\
\midrule
\multicolumn{5}{l}{\emph{Hard set} ($\ge 50$ faces)} \\
1 & 82.63 & 32.34 & 0.06259 & 0.3776 \\
2 & 86.23 & 48.50 & 0.05581 & 0.3888 \\
3 & 87.13 & 56.59 & 0.05316 & 0.3962 \\
4 & 88.02 & 60.18 & 0.05336 & 0.3955 \\
5 & \tabbest{88.92} & \tabbest{63.47} & \tabbest{0.05308} & \tabbest{0.3964} \\
\bottomrule
\end{tabular}

\end{minipage}\hfill
\begin{minipage}[t]{0.47\textwidth}
  \vspace{0pt}
  \centering
  \includegraphics[width=\linewidth]{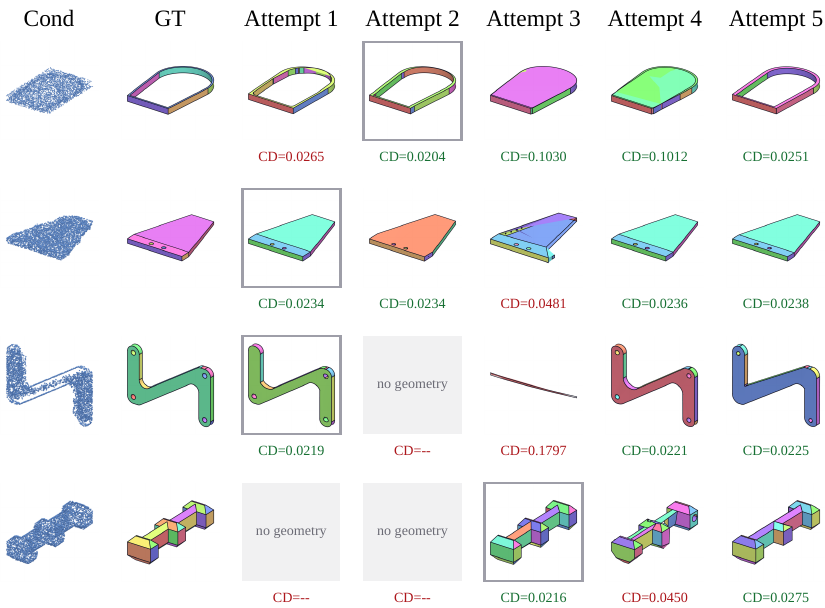}
  \captionof{figure}{Five independent samples (columns Attempt 1--5) for each of four
  conditioning clouds (Cond) with their ground truth (GT). Below each sample is its CD,
  green for a valid solid and red for an invalid or missing one; the frame marks the
  first valid sample kept by best-of-$K$.}
  \label{fig:bo5_draws}
\end{minipage}
\end{table}

The difference in cost is even larger: a single sample costs $19\times$ less
to generate and $75\times$ less to post-process than DualBrep, whose post-processing
refits the faces under $24$ axis-aligned rotations of the shape. Because a sample is
cheap, validity can be raised by taking several. Keeping the first valid solid among
$K$ independent samples, a rule that needs no ground truth, raises validity from
$80.0\%$ to $95.8\%$ at $K = 5$ on the full test set and from $32.3\%$ to $63.5\%$ on
a separate hard set of shapes with at least $50$ faces (Table~\ref{tab:bestofk}), without loss
of fidelity and still at $13\times$ lower total cost than DualBrep. The five
samples in Figure~\ref{fig:bo5_draws} agree on the overall shape and differ in local
topology; on the hard set at least one is valid far more often than a single one,
which indicates that failures are largely independent across samples.

\subsection{Ablations}
\label{sec:exp_ablations}

\begin{table}[t]
\centering
\caption{Ablations of grammar-constrained sampling and the validity ladder.}
\label{tab:ablation_grammar}
\label{tab:ablation_postprocess}
\small
\setlength{\tabcolsep}{3pt}
\begin{tabular}{lrrrr}
\toprule
\multicolumn{5}{@{}l}{\emph{(a) Grammar-constrained sampling}} \\
\cmidrule(lr){1-5}
\multicolumn{2}{l}{Sampling constraints} & Build\%$\uparrow$\tabdeltapad & Valid\%$\uparrow$\tabdeltapad & Mean tokens \\
\midrule
\multicolumn{2}{l}{Syntactic mask} & 91.53\tabdeltapad & 85.80\tabdeltapad & 1{,}316 \\
\multicolumn{2}{l}{\textbf{$+$ construction constraints (ours)}} & \tabbest{98.30}\tabdelta{+6.77} & \tabbest{89.70}\tabdelta{+3.90} & 898 \\
\midrule
\multicolumn{5}{@{}l}{\emph{(b) Post-processing validity ladder}} \\
\cmidrule(lr){1-5}
\multicolumn{2}{l}{Configuration} & Build\%$\uparrow$\tabdeltapad & Valid\%$\uparrow$\tabdeltapad & Post-proc. (s) \\
\midrule
\multicolumn{2}{l}{Analytic primitives}              & 99.41\tabdeltapad & 84.17\tabdeltapad & \tabbest{3.95} \\
\multicolumn{2}{l}{$+$ surface reconciliation}            & 99.16\tabdeltaneg{-0.25} & 85.68\tabdelta{+1.51} & 5.65 \\
\multicolumn{2}{l}{$+$ B-spline refit}               & 98.74\tabdeltaneg{-0.42} & 86.26\tabdelta{+0.58} & 8.38 \\
\multicolumn{2}{l}{\textbf{$+$ boundary snap (ours)}} & 98.41\tabdeltaneg{-0.33} & \tabbest{87.69}\tabdelta{+1.43} & 9.30 \\
\bottomrule
\end{tabular}
\end{table}

\paragraph{Grammar-constrained sampling.}
Table~\ref{tab:ablation_grammar}(a) compares two levels of masking. The syntactic
mask, standard practice for token-by-token generation of structured sequences
\citep{polygen2020, solidgen2023}, guarantees only that the stream parses into faces,
loops, and half-edges; the construction constraints add the grammar rules of
Section~\ref{sec:decoding}. They raise the build rate from $91.53\%$ to $98.30\%$ and
the validity rate from $85.80\%$ to $89.70\%$, and shorten the mean sequence from
$1{,}316$ to $898$ tokens, so more sequences terminate within the token budget and more
of those that terminate close into solids. Without any mask almost no sequence parses:
a small probability mass falls on illegal tokens at every step, and over roughly a
thousand tokens an error is almost certain.

\paragraph{Validity ladder.}
Switching on the rungs of Table~\ref{tab:ablation_grammar}(b) one at a time, in the
deployed order, lifts validity from $84.17\%$ with analytic primitives alone to
$87.69\%$, while post-processing time grows from $3.95$ to $9.30$ seconds and the
build rate falls by one point, because repair leaves some samples unexportable. The
repair rungs add only $3.52$ percentage points in total, so the validity comes mainly
from the model and the grammar, not from repair.

\begin{table}[t]
\centering
\caption{Validity and generated face count under each complexity prompt, AutoBrep versus \mbox{\method}.}
\label{tab:ablation_complexity}
\small

\begin{tabular}{lrrrrrr}
\toprule
\multirow{2}{*}{Complexity} & \multicolumn{3}{c}{AutoBrep} & \multicolumn{3}{c}{\method} \\
\cmidrule(lr){2-4} \cmidrule(lr){5-7}
 & Median $|F|$ & Mean $|F|$ & Valid\%$\uparrow$ & Median $|F|$ & Mean $|F|$ & Valid\%$\uparrow$ \\
\midrule
EASY ($< 25$)     & \phantom{0}6 & \phantom{0}9.4 & 76.29 & \phantom{0}8 & 11.5 & \tabbest{95.00} \\
MID ($25$--$49$)  & 30 & 33.3 & 46.59 & 32 & 40.6 & \tabbest{66.73} \\
HARD ($\ge 50$)   & 59 & 57.4 & 34.72 & 62 & 68.2 & \tabbest{40.33} \\
\bottomrule
\end{tabular}
\end{table}

\paragraph{Complexity prompting.}
Validity as a function of part complexity is the key quantity for direct \brep
generation. Under the same complexity prompt, \method's parts are slightly more complex than
AutoBrep's (median face counts $8$, $32$, and $62$ versus $6$, $30$, and $59$) and more
often valid in every bucket ($95.00$, $66.73$, and $40.33\%$ versus $76.29$, $46.59$,
and $34.72\%$; Table~\ref{tab:ablation_complexity}).

\paragraph{Sampling settings.}
Appendix~\ref{sec:app_sampling} sweeps temperature and top-$p$ around the defaults.
Unconditionally, a lower temperature raises validity at the cost of diversity, because
sampling concentrates on simple shapes. Under point-cloud conditioning, a slightly
lower temperature or tighter top-$p$ improves both validity and fidelity, so the
conditioned numbers of Section~\ref{sec:exp_cond}, taken at the untuned default, are
conservative.

\section{Conclusion}
\label{sec:conclusion}

We presented \method, an autoregressive \brep generator that builds closure into its
sequence grammar: a solid grows face by face along a frontier of open edges, and every
sequence allowed to complete describes a combinatorially closed, consistently oriented shell. Under
the same strict checker,
$81.7\%$ of \method's attempts on ABC-1M yield valid
solids, versus $49.0\%$ for the strongest baseline. On the distribution-level metrics
it is comparable to the strongest baselines. Conditioned on point clouds, it reaches
$80.0\%$ validity versus $51.6\%$ for the closest prior method at $65\times$ lower cost
per cloud, and multiple independent samples raise validity to $95.8\%$. The next steps
are to reduce the geometric error that causes most remaining failures
(Appendix~\ref{sec:limitations}) and to use the low sampling cost for post-training on
validity feedback.

\section*{AI Use Statement}
Large language models were used to polish the language of this paper and to assist with
parts of the experiments, such as reproducing baselines and giving feedback on the analysis
of results. All AI-assisted code and results were verified by the authors, who take full
responsibility for the content of this paper.

\bibliography{references/references}
\bibliographystyle{iclr2027_conference}

\appendix
\section{Additional results}
\label{sec:app_results}

\subsection{Sampling sensitivity}
\label{sec:app_sampling}

\begin{table}[t]
\centering
\caption{Sampling sensitivity of unconditional generation.}
\label{tab:ablation_sampling_uncond}
\small
\setlength{\tabcolsep}{4pt}
\begin{tabular}{lrrrrrr}
\toprule
Setting & Build\%$\uparrow$ & Valid\%$\uparrow$ & COV\%$\uparrow$ & MMD$\downarrow$ & JSD$\downarrow$ & Uniq\%$\uparrow$ \\
 & & & & ($\times 10^{2}$) & ($\times 10^{2}$) & \\
\midrule
\multicolumn{7}{l}{\emph{(a) Temperature, top-$p$ fixed at $p = 0.9$}} \\
$T = 0.8$ & \tabbest{99.71} & \tabbest{96.03} & 40.01 & 1.883 & 5.282 & 93.79 \\
$T = 0.9$ & 98.59 & 93.10 & 45.08 & 1.801 & 2.592 & 97.35 \\
\textbf{$T = 1.0$ (default)} & 97.50 & 82.69 & 53.21 & 1.661 & 1.537 & 98.35 \\
$T = 1.1$ & 93.76 & 72.21 & \tabbest{57.58} & \tabbest{1.593} & \tabbest{1.295} & \tabbest{98.76} \\
\midrule
\multicolumn{7}{l}{\emph{(b) Top-$p$, temperature fixed at $T = 1.0$}} \\
\textbf{$p = 0.9$ (default)} & \tabbest{97.50} & \tabbest{82.69} & 53.21 & 1.661 & 1.537 & 98.35 \\
$p = 0.95$ & 95.75 & 78.70 & 55.86 & 1.644 & 1.380 & \tabbest{98.99} \\
$p = 1.0$ & 87.02 & 62.98 & \tabbest{57.50} & \tabbest{1.583} & \tabbest{1.295} & 98.74 \\
\bottomrule
\end{tabular}
\end{table}

\begin{table}[t]
\centering
\caption{Sampling sensitivity of point-cloud-conditioned generation.}
\label{tab:ablation_sampling}
\small
\setlength{\tabcolsep}{6pt}
\begin{tabular}{lrrrr}
\toprule
Setting & Build\%$\uparrow$ & Valid\%$\uparrow$ & CD$\downarrow$ & F-score$\uparrow$ \\
\midrule
\multicolumn{5}{l}{\emph{(a) Temperature, top-$p$ fixed at $p = 0.9$}} \\
$T = 0.8$ & \tabbest{97.33} & 83.67 & 0.03697 & 0.4354 \\
$T = 0.9$ & 95.33 & \tabbest{84.33} & \tabbest{0.03617} & \tabbest{0.4415} \\
\textbf{$T = 1.0$ (default)} & 95.67 & 79.33 & 0.03754 & 0.4359 \\
$T = 1.1$ & 91.00 & 78.33 & 0.03918 & 0.4343 \\
\midrule
\multicolumn{5}{l}{\emph{(b) Top-$p$, temperature fixed at $T = 1.0$}} \\
$p = 0.8$ & \tabbest{98.33} & \tabbest{86.67} & \tabbest{0.03713} & \tabbest{0.4377} \\
\textbf{$p = 0.9$ (default)} & 95.67 & 79.33 & 0.03754 & 0.4359 \\
$p = 1.0$ & 86.00 & 74.33 & 0.03834 & 0.4327 \\
\bottomrule
\end{tabular}
\end{table}

In Tables~\ref{tab:ablation_sampling_uncond} and~\ref{tab:ablation_sampling} we sweep
temperature and top-$p$ one at a time around the defaults $T = 1.0$ and top-$p$ $= 0.9$, for
unconditional and point-cloud-conditioned generation, respectively. In the unconditional setting,
validity and diversity trade off. Lowering the temperature to $T = 0.8$ pushes validity
from $82.69\%$ to $96.03\%$, but coverage falls from $53.21$ to $40.01$, JSD rises from
$1.537$ to $5.282$, and uniqueness drops from $98.35\%$ to $93.79\%$. Raising the
temperature or widening top-$p$ does the opposite; $T = 1.1$ and top-$p$ $= 1.0$ give the
best distribution metrics, with validity down to $72.21\%$ and $62.98\%$. The extra
validity comes from simpler shapes: a lower temperature concentrates sampling on
high-probability simple shapes, and at $T = 0.8$ the median generated face count drops
from $14$ to $6$. Such shapes are easier to close, which raises validity, but the
generated set collapses onto them. Under point-cloud conditioning the behavior
differs, and the default is not the best setting in the sweep. Lowering the
temperature to $T = 0.9$ raises validity from $79.33\%$ to $84.33\%$ and gives the best
CD ($0.03617$) and F-score ($0.4415$) in that panel. Tightening top-$p$ to $0.8$ raises
validity to $86.67\%$ and the build rate from $95.67\%$ to $98.33\%$, with CD and
F-score improving as well. A slightly lower temperature or tighter top-$p$ improves
both validity and fidelity in the conditioned setting, so the numbers in
Section~\ref{sec:exp_cond}, taken at the untuned default, are conservative.

We nevertheless keep the default for every reported number, for two reasons. First,
sharpening the sampling distribution is not free. The point-cloud protocol has no
distribution-level metric: CD and F-score compare each sample with its own target
cloud and cannot detect a loss of diversity, so unchanged or better fidelity is no
evidence that nothing is lost. In the unconditional setting, where distribution
metrics exist, the corresponding sharpening ($T = 0.8$) raises JSD by a factor of
$3.4$ and gains its validity from simpler shapes. Second, reporting every number at
one untuned default keeps the comparison with the baselines free of sampler tuning on
our side; we prefer this to a validity gain found by tuning the sampler.
Both sweeps use their own sample pools, so their default rows differ from
Tables~\ref{tab:main_uncond_10k} and~\ref{tab:cond_pc}.

\subsection{Complexity prompting}
\label{sec:app_complexity}

The complexity token of a solid is \texttt{EASY} if $|F| < 25$, \texttt{MID} if
$25 \le |F| < 50$, and \texttt{HARD} otherwise. In Table~\ref{tab:ablation_complexity}
we prompt both models with each of the three tokens and report the median and mean
face count each prompt produces, together with the validity rate. AutoBrep's released
model accepts the same three prompts. The prompt does shift how complex the generated
parts are. Our median face counts are $8$, $32$, and $62$ ($14$ without a prompt), and
AutoBrep's are $6$, $30$, and $59$, each $2$--$3$ faces lower, so the buckets are
matched by prompt, not by produced face count. Under the same prompt \method's validity is higher
in every bucket, $95.00\%$, $66.73\%$, and $40.33\%$ versus $76.29\%$, $46.59\%$, and
$34.72\%$ for AutoBrep. Validity falls with complexity for both models; the token
steers the complexity of the output and does not itself raise validity.

\subsection{Additional unconditional baselines}
\label{sec:app_more_baselines}

\begin{table}[t]
\centering
\caption{Additional unconditional baselines under the protocol of
Table~\ref{tab:main_uncond_10k}. The \method row is repeated from that table.}
\label{tab:more_baselines}
\footnotesize
\setlength{\tabcolsep}{2.5pt}
\newsavebox{\morebaselinestab}
\sbox{\morebaselinestab}{%
\begin{tabular}{lrrrrrrrr}
\toprule
Method & \#params & \multicolumn{2}{c}{ms/face$\downarrow$} & Build\%$\uparrow$ & Valid\%$\uparrow$ & COV\%$\uparrow$ & MMD$\downarrow$ & JSD$\downarrow$ \\
\cmidrule(lr){3-4}
 & (M) & sampling & post-proc. &  &  &  & ($\times 10^{2}$) & ($\times 10^{2}$) \\
\midrule
\multicolumn{9}{l}{\textit{Released weights}} \\
BrepARG \citep{breparg2026} & 44 & 67.9$^{\ast}$ & 201$^{\ast}$ & 65.64 & 41.25 & 57.16 & 1.682 & 2.805 \\
HiFi-BRep \citep{hifibrep2026} & 363 & 175.7$^{\ast}$ & 142$^{\ast}$ & 69.16 & 67.94 & 48.17 & 1.718 & 2.156 \\
\midrule
\multicolumn{9}{l}{\textit{Trained on our data}} \\
BrepARG, fine-tuned & --$^{\dagger}$ & --$^{\dagger}$ & --$^{\dagger}$ & 46.02 & 31.08 & 58.15 & 1.599 & 1.551 \\
HiFi-BRep, fine-tuned & --$^{\dagger}$ & --$^{\dagger}$ & --$^{\dagger}$ & 40.22 & 37.66 & 44.78 & 1.796 & 5.354 \\
BrepGPT \citep{brepgpt2025} & 161 & 194.1$^{\ast}$ & 55.9$^{\ast}$ & 68.88 & 59.17 & 52.32 & 1.718 & 5.237 \\
\midrule
\textbf{\method} & 453 & 78.2 & 329 & 97.25 & 81.65 & 69.60 & 1.447 & 1.392 \\
\bottomrule
\end{tabular}}
\ifdim\wd\morebaselinestab>\linewidth
  \resizebox{\linewidth}{!}{\usebox{\morebaselinestab}}\sbox{\morebaselinestab}{\hbox to\linewidth{}}%
\else
  \usebox{\morebaselinestab}%
\fi
\par\vspace{2pt}\raggedright\noindent\hspace*{\dimexpr(\linewidth-\wd\morebaselinestab)/2\relax}%
\scriptsize
$^{\ast}$~Timed during the $10{,}000$-sample generation on an RTX 4090, not in the dedicated benchmark of Table~\ref{tab:main_uncond_10k}.
$^{\dagger}$~Same networks as the released model, adapted to inputs of up to $100$ faces; not re-timed.
\end{table}

Table~\ref{tab:more_baselines} adds BrepARG \citep{breparg2026}, HiFi-BRep
\citep{hifibrep2026}, and BrepGPT \citep{brepgpt2025} under the protocol of
Table~\ref{tab:main_uncond_10k}. With the released weights, BrepARG and HiFi-BRep turn
$41.25\%$ and $67.94\%$ of their attempts into valid solids, versus $81.65\%$ for \method,
which is also ahead on all three distribution metrics. The released HiFi-BRep model for
ABC is trained on solids with $4$ to $50$ faces, so we also fine-tune BrepARG and
HiFi-BRep on our training data. BrepGPT has no released weights, and we train it on our
training data with the configuration of its released code. Fine-tuning moves BrepARG
closer to our data (JSD from $2.805$ to $1.551$) but lowers its valid rate to $31.08\%$.
Fine-tuned HiFi-BRep is worse than the released model on every metric, and $89\%$ of the
shapes it builds have at most six faces. BrepGPT turns $59.17\%$ of its attempts into
valid solids, with a JSD of $5.237$. \method stays ahead of all five baseline rows on
validity and on the three distribution metrics. For BrepARG we use the authors' preprocessing, which
removes shapes whose faces or edges have duplicate bounding boxes. BrepGPT's released
conversion writes the sewn faces as a shell; we store each closed shell as a solid before
the validity check, without repairing any geometry, so an open shell still counts as
invalid.

\subsection{Coverage of program-based representations}
\label{sec:app_coverage}

We label every face of every solid in the ABC-1M test split with its OpenCASCADE surface
type ($142{,}254$ solids; $105{,}508$ after the size filter that defines the reference of
Table~\ref{tab:main_uncond_10k}). Sketch-and-extrude with line, arc, and circle profiles,
the operator set of DeepCAD \citep{deepcad2021}, SkexGen \citep{skexgen2022}, Text2CAD
\citep{text2cad2024}, and the training programs of CAD-Recode \citep{cadrecode2025} and
cadrille \citep{cadrille2026}, produces only planar and cylindrical faces, so a solid with
any other face type lies outside its exact reach; indeed, every face that CAD-Recode and
cadrille produce on the $1{,}000$ clouds of Table~\ref{tab:cond_pc} is planar or
cylindrical. On our reference, $46.3\%$ of solids contain such a face (cones, spheres, and
tori from revolves, chamfers, and fillets), and $20.9\%$ contain a free-form surface;
among solids with at least $50$ faces the shares are $63.3\%$ and $34.2\%$, and on the
unfiltered split $52.6\%$ and $28.7\%$. Re-testing every non-analytic face with OCCT
canonical-surface recognition at a loose tolerance still leaves $45.1\%$ and $19.0\%$, so
the counts are not an artifact of analytic surfaces stored as splines. These are
necessary conditions only: a solid of planes and cylinders need not have a compact
extrude program, so $53.7\%$ is an upper bound on what these methods can reproduce
exactly. A richer language such as full CadQuery, with revolve and fillet, could reach
the analytic surfaces, but about one solid in five still needs a free-form surface.

\section{Implementation details}
\label{sec:app_impl}

\subsection{Model and codec}

The sequence model is a GPT-style decoder-only transformer \citep{gpt32020} with $24$
layers, width $1{,}024$, a SwiGLU feed-forward block \citep{swiglu2020} of width
$4{,}096$, and $16$ query heads that share $4$ key/value heads of dimension $64$.
Positions are encoded with rotary embeddings \citep{rope2024} of base $10^4$, dropout
$0.1$ is applied on the embedding and feed-forward paths, and the maximum sequence
length is $8{,}192$ tokens, including the point-cloud prefix. The model has $406$\,M parameters. The geometry codec has the same
architecture as AutoBrep's \citep{autobrep2025}. Its face and edge decoders, which turn
geometry tokens into face grids and edge curves, add $47$\,M parameters, so
Table~\ref{tab:main_uncond_10k} lists $453$\,M in total. For point-cloud conditioning,
the frozen Michelangelo shape encoder \citep{michelangelo2023} maps the input cloud to
a fixed block of $257$ latent tokens of width $768$, which are projected to the model
width and prepended to the sequence as a prefix.

\subsection{Token costs and caps}

Each FSQ token takes one of $1{,}000$ codes ($8 \cdot 5 \cdot 5 \cdot 5$), and each
bounding-box token one of $1{,}024$ levels. Opening a new edge costs $11$ tokens:
\texttt{NEW\_EDGE}, $6$ bounding-box and $2$ FSQ tokens, \texttt{DIR}, and
\texttt{LABEL}. Closing an open edge with \texttt{REUSE} costs $1$ token. A face costs
$11$ tokens for its opening token and $10$ geometry tokens, plus \texttt{F\_END} and the
delimiters of its loops. Measured on generated sequences, the amortized cost is $44.1$
tokens per face for unconditional generation and $43.8$ under point-cloud conditioning.

The representation is bounded by $N = 512$ primitives per solid (vertices, edges, and
faces together), $64$ edges and $64$ loops per face, and $68$ half-edges per loop.
During sampling the mask enforces the last two caps: once a loop holds $68$
half-edges, only \texttt{L\_END} remains permitted, and once a face holds $64$ loops,
only \texttt{F\_END} remains.

\paragraph{Edge cap.}
A closed, connected shell whose faces are simply connected satisfies the Euler relation
$|V| - |E| + |F| = 2 - 2g$ with genus $g \ge 0$, so it consists of
$|V| + |E| + |F| = 2|E| + 2 - 2g \le 2|E| + 2$ primitives. Requiring $2|E| + 2 \le N$
gives $E_{\max} = \lfloor (N-2)/2 \rfloor = 255$ for $N = 512$. By the Euler--Poincar\'e
formula, each inner loop adds one to the right-hand side of the Euler relation, so a
shell with holes in its faces can exceed the budget at $E_{\max}$ edges; such a
sequence fails at parse time and counts as a failed attempt.

\subsection{Growth order}

We seed from the face with the fewest edges. The candidates at each step are the
unplaced faces whose outer loop touches the frontier; among them we place the one that
leaves the smallest frontier and break ties in favor of the face that closes the
longest-open edge. If no candidate exists, which can happen on shapes with holes, the
traversal restarts from the same seed in breadth-first order, so every solid that
breadth-first growth can serialize is still serialized.

\subsection{Post-processing}

Vertices are positioned at the decoded curve endpoints, and any offset between endpoint
positions is a geometric error left to post-processing. The validity ladder first
builds the solid with analytic primitives, then applies surface reconciliation, which
rigidly pulls each face's surface toward its incident edge curves, and then refits all
faces as B-splines. The first result that passes the strict validity check
(Appendix~\ref{sec:app_metrics}) is returned. If none passes, a final boundary snap
moves the boundary samples of each face grid onto its incident edges and rebuilds.
Sewing and shape-healing tolerances are not absolute; they scale with the extent of the
decoded shape, which need not fill the normalized cube.

\subsection{Training and inference}

We train the sequence model with AdamW \citep{adamw2019}, weight decay $0.05$, and
$\beta = (0.9, 0.95)$, for $300{,}000$ steps at a global batch of $64$ sequences
($16$ per GPU on $4$ GPUs). The learning rate warms up linearly over $1{,}000$ steps to
a peak of $2 \times 10^{-4}$ and then decays in a single step to one tenth of its peak
after two thirds of the steps, instead of following a cosine schedule. The cross-entropy
on structural (non-geometry) tokens, i.e., the grammar tokens, \texttt{DIR}, and \texttt{REUSE}, is
weighted by $2$, and we add a z-loss \citep{stmoe2022} with weight $10^{-4}$. Training uses
fully sharded data parallelism \citep{fsdp2023} with bf16 mixed precision on NVIDIA
GPUs. The
data-side choices, complexity rebalancing and rotation augmentation, are described in
Appendix~\ref{sec:app_data}.

At inference we sample with temperature $T = 1.0$ and nucleus sampling with top-$p$ $= 0.9$,
without classifier-free guidance, under a total sequence budget of $8{,}192$ tokens. The
prompt is \texttt{BOS} followed by a complexity token, which is \texttt{UNCOND} unless a
complexity bucket is requested (Appendix~\ref{sec:app_complexity}).

\section{Dataset}
\label{sec:app_data}

\paragraph{Corpus.}
We prepare the ABC-1M split \citep{abc2019, autobrep2025}. Each solid is converted into
a fixed-size tensor representation: a $32 \times 32$ grid of points sampled from each face's
parametric surface together with a per-cell trim mask, $32$ points sampled along each
edge, a position for each vertex, and the full loop and half-edge incidence. A solid is
accepted if it has at most $100$ faces, at most $400$ primitives in total, at most $64$
edges per face, and at most $68$ half-edges per loop. The converted training split
contains $492{,}820$ solids and the validation split $8{,}707$.

\paragraph{Filtering.}
Following AutoBrep \citep{autobrep2025}, we reject solids with a face that has no
edge, with an edge that does not bound exactly two faces, and with a tiny edge or face,
that is, one whose bounding box is smaller than $1/1{,}024$ of the solid's largest axis
extent along all three axes. We also reject solids with an edge whose two endpoints are
the same vertex and solids with a face whose trim mask is empty.

\paragraph{Complexity rebalancing.}
Simple parts dominate the corpus, and a model trained on the raw distribution underfits
the long tail of complex parts. Following AutoBrep \citep{autobrep2025}, we downsample simple shapes
during training: a solid with fewer than $25$ faces is kept with probability $0.25$
each time the data loader reaches it, so simple shapes are seen less often but are not
removed. Validation and evaluation data are never downsampled.

\paragraph{Augmentation.}
After normalization to $[-1,1]^3$, each training solid is serialized four times: once
as is and once for each quarter turn about the $z$ axis ($90^\circ$, $180^\circ$, and
$270^\circ$). These rotations map the cube to itself and preserve the axis alignment typical of
mechanical CAD; we do not use arbitrary rotations. After each rotation the face grids
and edge orientations are re-canonicalized before serialization, because the canonical
form is defined geometrically and a rotation without re-canonicalization would silently
change the training target.

\section{Metrics and evaluation protocol}
\label{sec:app_metrics}

\paragraph{Unit of comparison.}
Every method writes STEP files, so the STEP file is the unit of comparison: we load it,
mesh it, sample its surface, and score it. Scoring a method's internal representation
instead would evaluate each method on a different object. The baseline numbers we
report are therefore our own measurements, not the values published in the respective
papers.

\paragraph{Validity.}
A shape is valid if \texttt{BRepCheck\_Analyzer} accepts it at the shape's native
tolerances, it contains at least one \texttt{TopAbs\_SOLID}, and no
\texttt{TopAbs\_FACE} or \texttt{TopAbs\_SHELL} lies outside a solid. The last two
conditions make this a watertightness check: \texttt{BRepCheck} alone verifies that
each sub-shape is well formed but not that the shell is closed, so a set of clean but
entirely unsewn faces passes it. We apply the same predicate and tolerances to every
method. Each STEP file is scored in a forked subprocess that is killed after a
wall-clock budget, so a hang in the CAD kernel can neither stall the evaluation
nor silently raise any method's rate.

\subsection{Point-cloud-conditioned protocol}
\label{sec:app_protocol}

DualBrep's post-processing relies on an OCCT repair routine whose behavior differs
across OCCT versions, so DualBrep's validity rate depends on the installed kernel. We
installed the version DualBrep specifies, took the $1{,}000$ test clouds from its
published test list, and measured the $51.6\%$ of Table~\ref{tab:cond_pc} in that
environment. \method's post-processing does not use this routine. DualBrep's
post-processing refits the faces under each of $24$ axis-aligned rotations of the
shape and keeps the first that sews into a solid.

\section{Limitations}
\label{sec:limitations}

\begin{figure}[t]
  \centering
  \includegraphics[width=0.78\textwidth]{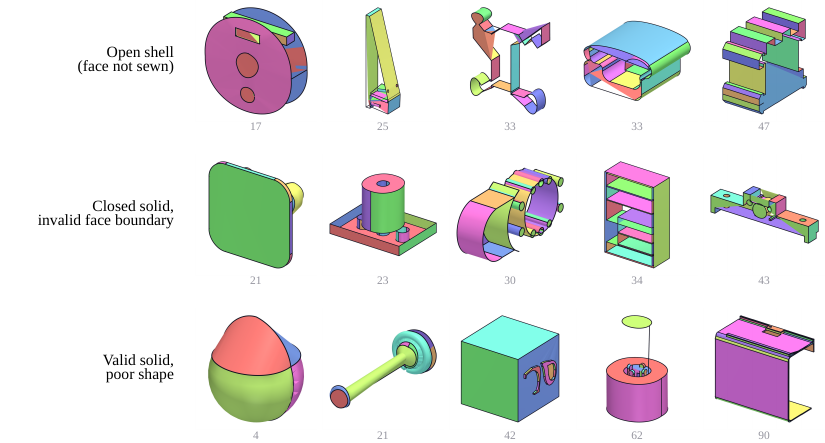}
  \caption{Failure cases of \method, one class per row: open shell (a face not sewn), closed solid with an invalid face boundary, and valid solid of poor shape.}
  \label{fig:failure_modes}
\end{figure}

Our guarantee stops at the combinatorial level, and apart from the attempts that fail
to parse (Section~\ref{sec:protocol}), the remaining failures are geometric: acceptance
as a watertight solid still depends on how accurately surfaces and curves are fitted.
Because the grammar describes a single connected shell, solids with internal voids or
non-manifold edges lie outside the grammar and cannot be serialized. Figure~\ref{fig:failure_modes} shows three classes of
failure. In the first, the fitted surface of a face departs from the edge curves that
bound it, sewing fails, and the shell is left with an opening. In the second, the
shell sews into a closed solid with pairwise opposite half-edge orientations, as the
grammar guarantees, but the boundary curve of a face self-intersects on its surface or
crosses another boundary of the same face. The trimmed region is then invalid and the
kernel rejects the face. This class is the most common. In the third, the solid passes
all checks yet is of poor quality. Passing the watertight check only says that the
shell is closed; it does not rule out intersections between faces, degenerate sliver faces, or
shapes that are hard to edit further in CAD. This class is most common among complex
shapes.

The validity gap to the baselines in Table~\ref{tab:main_uncond_10k} reflects the
serialization, the model, and the training together; we have not compared the growth order
with an alternative layout on the same model.

\makeatletter\setlength{\@fptop}{0pt}\makeatother

\end{document}